\documentclass[10pt,twocolumn,letterpaper]{article}

\usepackage[pagenumbers]{cvpr} 

\usepackage[T1]{fontenc} 
\usepackage{multirow}

\usepackage{microtype}

\newcommand{\af}{ArtiFixer\xspace}
\newcommand{\vipfixer}{ViPFixer\xspace}
\newcommand{\ours}{\vipfixer} 
\newcommand{\vacodec}{view-adaptive VAE coding\xspace}
\newcommand{\pmem}{APM\xspace}

\newcommand{\taurope}{\mbox{VSRoPE}\xspace}
\newcommand{\vsrope}{\mbox{VSRoPE}\xspace}   
\newcommand{\psnrc}{mPSNR\xspace}

\newcommand{\lpipsc}{mLPIPS\xspace}

\newcommand{\up}{$\uparrow$}
\newcommand{\dn}{$\downarrow$}

\definecolor{reported}{gray}{0.45}

\newcommand{\na}{--}

\definecolor{cvprblue}{rgb}{0.21,0.49,0.74}
\usepackage[pagebackref,breaklinks,colorlinks,allcolors=cvprblue]{hyperref}

\def\confName{CVPR}
\def\confYear{2027}

\title{ViPFixer: View-Aware Video Diffusion with Anchored Photographic Memory for Repairing 3D Gaussian Splatting Renders}

\author{
Minh-Quan Viet Bui\textsuperscript{1} \quad
Pablo Garrido\textsuperscript{2} \quad 
Juan Luis Gonzalez\textsuperscript{2}\footnotemark[1] \quad
Munchurl Kim\textsuperscript{1}\footnotemark[1] \\[1.5ex]
\textsuperscript{1}KAIST \quad
\textsuperscript{2}Move78 \quad
}

\begin{document}
\twocolumn[{%
\renewcommand\twocolumn[1][]{#1}%

\maketitle

\begin{center}
\captionsetup{type=figure}
\includegraphics[width=0.92\textwidth]{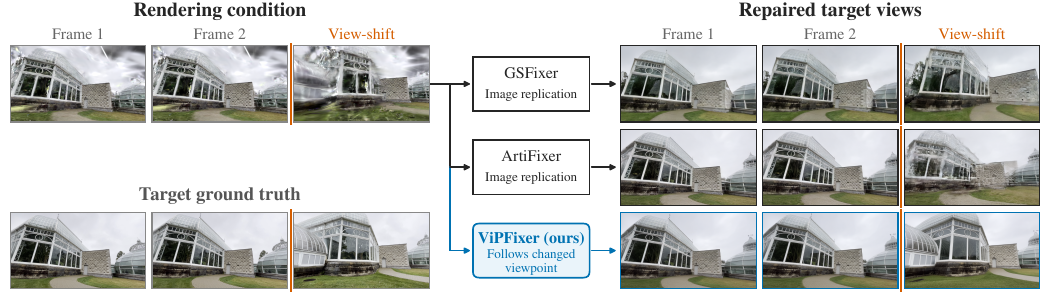}
\captionof{figure}{\textbf{Image replication at a view shift.} Three consecutive frames from one benchmark sequence, with a view shift at the third frame. Ground truth is shown for reference only. Given an arbitrary sequence of target viewpoints, GSFixer~\cite{yin2026gsfixer} and \af~\cite{delutio2026artifixer} replicate the view from before the transition. In contrast, \vipfixer produces high-quality and 3D-consistent generated results.}
\label{fig:teaser}
\end{center}%
}]
{
  \renewcommand{\thefootnote}%
    {\fnsymbol{footnote}}
  \footnotetext[1]{Co-corresponding authors.}
}

\begin{abstract}
Video diffusion models are a leading tool for fixing 3D scene renderings, thus turning a damaged render into a clean, temporally coherent video along a camera path.
We show that the very temporal prior that ensures these fixers' coherence also renders them unreliable as 3D generators.
At an abrupt viewpoint change (a view shift),  
(i) the video VAE compresses pre- and post-transition frames into a single shared latent
and (ii) the 3D RoPE associates the previous latent frame with the closest reference, biasing the model toward image replication.
To address these issues, we introduce \vipfixer. Equipped with 
\emph{\vacodec} and \emph{View-Shift-RoPE (VSRoPE)}, \vipfixer encodes every camera group on its own and learns a view-dependent temporal positional encoding for camera-aware self-attention.
Furthermore, our design choices allow \vipfixer to inject
reference photos directly into its self-attention as \emph{Anchored Photographic Memory (APM)}. 
By keeping the photographic evidence anchored in the cache, \pmem also stabilizes causal generation over long horizons.
Unlike fixer methods that rely on smoothness bias, \vipfixer avoids image replication of the previous view in rendered regions and boosts PSNR by 0.90 dB along with markedly sharper perceived quality for transition frames on our view-shift benchmark.
At a lower inference cost, \vipfixer yields state-of-the-art results on standard Nerfbusters and DL3DV datasets. \vipfixer paves the way for reliable video-based 3DGS repair across discontinuous trajectories and long camera rollouts.

\end{abstract}

\section{Introduction}
\label{sec:intro}

3D Gaussian Splatting (3DGS)~\cite{kerbl20233dgs} enables efficient scene reconstruction and novel view synthesis (NVS), with extensions to sparse-view reconstruction~\cite{charatan2024pixelsplat,chen2024mvsplat}, dynamic scenes~\cite{park2025splinegs,bui2026mobgs,lei2025mosca,park2026webspline,wang2026worldtree}, and feed-forward reconstruction~\cite{park2026ecosplat,bui2026airsplat}.
Despite this progress, under-observed or occluded regions remain prone to floaters, holes, and distorted appearance when rendered from novel viewpoints~\cite{wu2025difix3d,liu2024gs_enhancer}.
To repair these defects, image-based methods such as Difix3D+~\cite{wu2025difix3d} and GSFix3D~\cite{wei2025gsfix3d} condition the image diffusion models on degraded renders and use their generative priors to recover clean images.
However, independent per-view repair does not jointly model how the outputs should agree along a camera trajectory.
Video-based methods address this limitation by jointly repairing chunks of rendered views, leveraging the cross-frame context of video models to improve consistency~\cite{liu2024gs_enhancer,wu2025genfusion,yin2026gsfixer,vuong2026fixanything}.
Within this line of work, ArtiFixer~\cite{delutio2026artifixer} builds on Wan2.1-14B~\cite{wan2025wan}, utilizing opacity mixing and camera-ray conditioning to improve generation quality and produce realistic renderings from raw degraded 3DGS outputs.
It further distills the model into an efficient autoregressive generator that carries context across successive chunks, extending video-based 3DGS repair to efficient long-horizon camera paths.

\begin{figure}[t]
\centering
\includegraphics[width=\columnwidth]{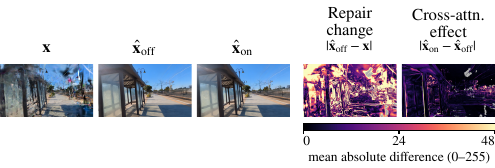}
\caption{
\textbf{Effects of reference-image cross-attention.} 
$\mathbf{x}$ is the initial render. $\hat{\mathbf{x}}_{\mathrm{on}}$ and $\hat{\mathbf{x}}_{\mathrm{off}}$ are the \af's outputs with and without reference-image cross-attention, respectively. We observe only minor differences between $\hat{\mathbf{x}}_{\mathrm{off}}$ and $\hat{\mathbf{x}}_{\mathrm{on}}$ (rightmost heatmap). On the other hand, $\hat{\mathbf{x}}_{\mathrm{off}}$ still recovers most of the image degradation even without cross-attention.
}
\label{fig:xattn_motivation}
\end{figure}

However, the temporal continuity that helps these video-based 3DGS-fixer models improve performance can also disagree with the camera trajectories they are asked to follow. 
At an abrupt view shift, neighboring frames no longer exhibit smooth viewpoint changes, yet the video model may keep generating replicated content from the previous views.
\cref{fig:teaser} shows this \emph{image replication} bias in GSFixer~\cite{yin2026gsfixer} and ArtiFixer~\cite{delutio2026artifixer} despite receiving strong rendering conditions from the 3D primitives.
Two inherited architectural components expose this mismatch: (i) First, temporal VAE compression packs pre- and post-transition frames into a shared latent frame, mixing discontinuous observations from different viewpoints into the same latent representation; (ii) Second, the temporal axis of 3D rotary position embedding (3D RoPE) ~\cite{su2024roformer,wan2025wan} assigns consecutive positions regardless of viewpoint changes, showing that attention receives identical temporal spacing for both a smooth step and an abrupt view shift.
This distinction matters because a user-specified repair trajectory can request views in a new order or revisit a region over a long horizon. As such, adjacent frames in the requested sequence need not be continuous in viewpoint like standard videos. 
Furthermore, 3DGS enhancers can benefit from anchoring the repaired content to observed scene regions.
Although input photographs provide this evidence, our diagnostics in \cref{fig:xattn_motivation} reveal that the reference image cross-attention commonly adopted in the literature~\cite{delutio2026artifixer, yin2026gsfixer} has little effect on render-covered content, leaving this crucial source of scene information unexploited.

To address these drawbacks, we present \textbf{\ours}, which is robust under both flexible camera trajectories and standard smooth camera trajectories. \ours designs a \emph{View-Aware Latent Representation} with \emph{\vacodec} and \textbf{View-Shift-RoPE (\taurope)} to reduce the conflict between the video model's temporal priors and 3D consistency. View-adaptive VAE coding adapts group-wise VAE processing~\cite{wang2025multishotmaster} to encode each continuous group of target renders independently.
Although separating the groups resolves latent mixing, their latent frames would still receive consecutive temporal positions.
To overcome this, we propose \textbf{\taurope}, which replaces latent-frame indices on the temporal axis with camera-dependent coordinates, i.e., learnable gaps for view shifts, while unit steps retain the original spacing within each continuous camera group.
We adapt the model to this representation via a rank-64 LoRA~\cite{hu2022lora}, following the ArtiFixer's distillation framework~\cite{delutio2026artifixer}.
To strengthen reference conditioning, we propose \textbf{Anchored Photographic Memory (\pmem)} to replace the reference cross-attention with a persistent prefix of photo-derived self-attention keys and values (KV) cache, granting every generated chunk direct access to the input photos.
To evaluate \taurope's and \pmem's capabilities, we introduce a new benchmark, \textbf{\emph{Flexible Target Camera Trajectory Rollouts}}, covering abrupt view shifts and long-horizon revisits (\cref{sec:exp:new}).
On this benchmark, \ours achieves the best reported ground-truth image-quality scores and revisit PSNR and LPIPS, reducing transition-frame LPIPS by 27.7\% relative to ArtiFixer (\cref{tab:jump}).
Although designed for flexible trajectories, \vipfixer also improves PSNR and perceptual quality on continuous trajectories (\cref{tab:main}).
We achieve these gains within the same model budget as the baseline~\cite{delutio2026artifixer}, while \pmem eliminates recurring reference cross-attention computations. Unlike prior methods that enforce reference anchoring via cross-attention, \ours minimizes architectural modifications, allowing LoRA adaptation to focus on 3D consistency while preserving the pretrained video prior. Consequently, reference anchoring emerges naturally at inference time. Our contributions are summarized as follows:
\begin{itemize}[leftmargin=*,itemsep=1pt,topsep=2pt]
\item We \textit{first} identify latent mixing and camera-agnostic temporal positions as two architectural mismatches at view shifts in video-based 3DGS fixers.
\item We present a new View-Aware Latent Representation that adapts \vacodec and includes \taurope to make view shifts explicit to the diffusion transformer.\looseness=-1
\item We introduce \pmem to strengthen the reference-view conditioning through photo-derived self-attention KV caches, enabling reliable generations in observed regions.
\item We construct the \textit{first benchmark suite} for Flexible Target Camera Trajectory Rollouts, \textit{evaluating performance on abrupt view shifts and long-horizon revisits}.
\item Unlike the most recent state-of-the-art baseline, \ours achieves PSNR gains of 0.90\,dB at view-shift transitions, of 1.32\,dB on the unseen Nerfbusters~\cite{warburg2023nerfbusters} dataset, and of 0.68\,dB on the sparse reconstruction DL3DV~\cite{ling2024dl3dv} dataset.
\end{itemize}
\section{Related Work}
\label{sec:related}
\paragraph{Sparse-view reconstruction for novel view synthesis.}
Neural radiance fields~\cite{mildenhall2020nerf} and 3D Gaussian splatting~\cite{kerbl20233dgs,wu20253dgut} render high-fidelity images near observed viewpoints, but the rendering quality degrades rapidly away from the input views under sparse capture due to the underconstrained geometry. To alleviate this ambiguity, prior methods propose to enforce geometric regularization using depth and surface-normal estimates, such as SparseNeRF~\cite{wang2023sparsenerf} distills local depth rankings, DNGaussian~\cite{li2024dngaussian} regularizes Gaussians with monocular depth, and DN-Splatter~\cite{turkulainen2025dnsplatter} integrates both depth and normal cues. More recently, visual geometry models have powered feed-forward 3DGS predictors that infer Gaussian primitives in a single forward pass. DepthSplat~\cite{xu2025depthsplat} combines multi-view cost volumes with monocular depth features, whereas SPFSplat~\cite{huang2025spfsplat} and EcoSplat~\cite{park2026ecosplat} leverage MASt3R~\cite{leroy2024mast3r} backbones for pose-free reconstruction respectively. AirSplat~\cite{bui2026airsplat} adapts Depth Anything 3~\cite{lin2025depthanything3} through pose alignment and opacity refinement to estimate the 3D Gaussians from a diverse number of input views. Despite demonstrating the importance of geometric priors for sparse-view synthesis, reconstruction-only approaches still struggle to recover unobserved content or regions hidden by occlusions.

\paragraph{Generative repair for novel view synthesis.}
Generative priors complement reconstruction by repairing degraded renders and synthesizing plausible content in unobserved regions.
Early works address rendering artifacts in distinct ways. For instance, Nerfbusters~\cite{warburg2023nerfbusters} removes floaters with a local 3D diffusion prior, GANeRF~\cite{roessle2023ganerf} introduces adversarial reconstruction and image refinement, and NeRFLiX~\cite{zhou2023nerflix} restores views by aggregating neighboring reference images.
More recently, Difix3D+~\cite{wu2025difix3d} is the first to use a fine-tuned single-step image diffusion model to jointly process the degraded render and a reference view. GSFix3D~\cite{wei2025gsfix3d} extends this pipeline and employs a diffusion model conditioned on both mesh and Gaussian renders.

To improve quality and cross-view coherence, video-based methods leverage the temporal priors of video diffusion models.
3DGS-Enhancer~\cite{liu2024gs_enhancer} restores degraded rendered sequences using a spatiotemporal denoising U-Net adapted from Stable Video Diffusion~\cite{blattmann2023svd}. While GenFusion~\cite{wu2025genfusion} iteratively incorporates restored RGB-D video frames from the video model to progressively expand scene coverage.
GEN3C~\cite{ren2025gen3c} instead maintains a point-cloud 3D cache and conditions video generation on cache renders along the target path.
To strengthen alignment with observed content, GSFixer~\cite{yin2026gsfixer} conditions a video model on geometric and semantic reference features, and FixAnything~\cite{vuong2026fixanything} uses geometry-aware preference optimization to improve the multi-view consistency.
Most recently, \af~\cite{delutio2026artifixer} adapts a 14B Wan video model~\cite{wan2025wan} into a few-step autoregressive fixer with opacity-aware conditioning and learned camera-ray embeddings, enabling state-of-the-art results of repairing degraded 3DGS renders over long-horizon sequences.

Despite these advances, current video-based 3DGS-fixers largely assume continuous camera trajectories for the target views. Yet a practical 3D enhancer must also handle abrupt view shifts and long-horizon revisits. As illustrated in \cref{fig:teaser}, inherited temporal smoothness priors can harm the camera condition of the 3D fixers, causing the replication of the preceding frame instead of adapting to an abrupt viewpoint change, resulting in unreliable 3D generation.
Furthermore, our diagnostic study shows that the common design of injecting reference features through cross-attention~\cite{delutio2026artifixer,yin2026gsfixer} has limited influence in generated results (\cref{fig:xattn_motivation}).
To overcome these limitations, \ours pairs a view-aware latent representation with \pmem, improving artifact removal and scene-context alignment across both smooth and arbitrary camera trajectories.

\section{Method}
\label{sec:method}

\begin{figure*}[t]
\centering
\includegraphics[width=0.85\textwidth]{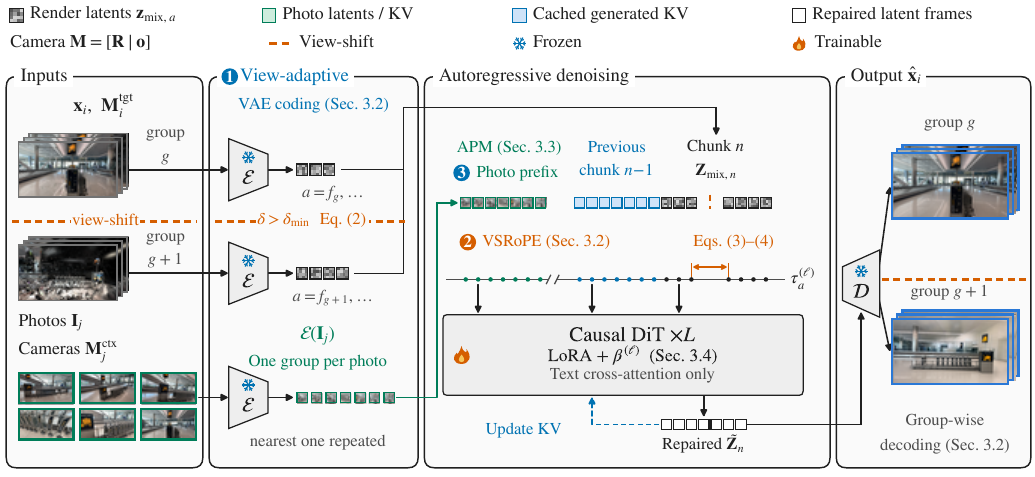}
\caption{\textbf{Overview of \vipfixer.} (1) View-adaptive VAE coding  (\cref{sec:method:representation}) starts a new camera group where the view shift $\delta$ between adjacent target cameras exceeds $\delta_{\min}$ (\cref{eq:view_shift}); the frozen $\mathcal{E}$ encodes each group separately, so no latent frame mixes the two views. (2) \taurope (\cref{sec:method:representation}) maps $d_a$ to $\tau_a^{(\ell)}$ (\cref{eq:view_change,eq:tau}), giving unit steps within a group and a larger learned step at the view shift (orange double-headed arrow). (3) \pmem (\cref{sec:method:pmem}) encodes the input photos as single-frame groups into a photo prefix whose self-attention keys and values are kept for the whole rollout. Each chunk $\mathbf{Z}_{\mathrm{mix},n}$ is iteratively denoised while attending to the photo prefix, chunk $n{-}1$, and itself; reference cross-attention is removed. Repaired chunks $\tilde{\mathbf{Z}}_n$ are decoded per group into $\hat{\mathbf{x}}_i$.}
\label{fig:method}
\end{figure*}

\subsection{Video Diffusion for 3DGS Refinement}
\label{sec:method:prelim}
\label{sec:method:prior}

 Given 3D Gaussians $\mathcal{G}$~\cite{kerbl20233dgs, wu20253dgut} reconstructed from input images $\{\mathbf{I}_j\}_{j=1}^{V_\text{ctx}}$ with camera poses $\{\mathbf{M}^{\text{ctx}}_j\}_{j=1}^{V_\text{ctx}}$ and known intrinsics, \ours repairs the rendered target views $\{\mathbf{x}_i\}_{i=1}^{V_\text{tgt}}$ at poses $\{\mathbf{M}^{\text{tgt}}_i\}_{i=1}^{V_\text{tgt}}$ to produce $\{\hat{\mathbf{x}}_i\}_{i=1}^{V_\text{tgt}}$. 
We represent each camera by its camera-to-world extrinsic matrix $\mathbf{M}=[\mathbf{R}\mid\mathbf{o}]\in\mathbb{R}^{3\times4}$, where $\mathbf{R}\in\mathrm{SO}(3)$ denotes its rotation and $\mathbf{o}\in\mathbb{R}^3$ represents its center in world coordinates. 
We build \ours upon ArtiFixer~\cite{delutio2026artifixer}, an autoregressive adaptation of Wan~\cite{wan2025wan}. \cref{fig:method} illustrates an overview of our ViPFixer.

First, the frozen VAE encoder $\mathcal{E}$ maps each padded continuous group of $4k+1$ rendered target frames $\mathbf{x}_i$ into $k+1$ latent frames $\mathbf{z}_a$. Lowercase $\mathbf{z}$ denotes a single latent frame, while uppercase $\mathbf{Z}$ denotes a chunk of latent frames. We use $a,b$ to index latent frames and $n$ to index autoregressive chunks. Opacity mixing~\cite{delutio2026artifixer} yields $\mathbf{z}_{\mathrm{mix},a}$, which we concatenate along the temporal dimension into chunks $\mathbf{Z}_{\mathrm{mix},n}$. Starting from $\mathbf{Z}_{\mathrm{mix},n}$, we iteratively denoise the current chunk. At each denoising iteration, the diffusion transformer processes patch-embedded tokens through $L$ blocks, and predicts a flow-matching velocity. The resulting repaired chunks $\tilde{\mathbf{Z}}_n$ are assembled and decoded into RGB frames $\hat{\mathbf{x}}_i$. Within each block's self-attention, Wan's 3D RoPE~\cite{su2024roformer,wan2025wan} partitions query $\mathbf{q}$ and key $\mathbf{k}$ channels into temporal, height, and width bands, rotating each band by its corresponding coordinate. For query position $\mathbf{p}=(a,h,w)$ and key position $\mathbf{p}'=(b,h',w')$, the combined block-diagonal rotation $\mathbf{R}_{\mathrm{3D}}$ yields the attention logit as:
\begin{equation}
s_{\mathbf{p}\mathbf{p}'}=
{\mathbf{q}_{\mathbf{p}}^{\top}
\mathbf{R}_{\mathrm{3D}}(b-a,\Delta h,\Delta w)
\mathbf{k}_{\mathbf{p}'}}/\sqrt{d_{\mathrm{h}}},
\label{eq:rope}
\end{equation}
where $s_{\mathbf{p}\mathbf{p}'}$ denotes the pre-softmax scalar attention score between the query at $\mathbf{p}$ and the key at $\mathbf{p}'$, $d_{\mathrm{h}}$ is the attention-head dimension, $\Delta h=h'-h$, and $\Delta w=w'-w$. 

\paragraph{Reference cross-attention.} Existing works~\cite{delutio2026artifixer, yin2026gsfixer} use a subset of evenly spaced context images selected from the full set $\{\mathbf{I}_j\}_{j=1}^{V_\text{ctx}}$, encode them independently using $\mathcal{E}$, and feed them into the diffusion transformer as cross-attention references, analogous to the text conditioning branch.


\paragraph{Design considerations of \ours.} 
Temporal VAE compression and standard 3D RoPE are designed for videos with smooth viewpoint changes. As diagnosed and illustrated in \cref{fig:teaser}, these temporal smoothness priors can conflict with the camera control conditioning, and override it in the later layers of the DiT, yielding unreliable generations. As shown in ~\cref{fig:method}, \ours adopts a \vacodec strategy to prevent latent mixing across camera discontinuities, and introduces \emph{View-Shift-RoPE (\taurope)} to adjust temporal attention spacing based on view shifts. Together, these modules bridge the mismatch between the model's temporal continuity prior and the target camera trajectory under diverse view changes, while preserving the baseline's high-quality performance on standard, smooth trajectories (\cref{sec:method:representation}). To further improve generation fidelity, we strengthen reference conditioning via \emph{Anchored Photographic Memory (\pmem)}. Prior works~\cite{yin2026gsfixer, delutio2026artifixer, liu2024gs_enhancer} inject the reference images into the cross-attention route which is commonly used for global context~\cite{wan2025wan}. From our analysis (\cref{fig:xattn_motivation}, \cref{tab:ablation}), the cross-attention route is found to be ineffective for reference images, yielding weak enhancement to generative models. Hence, in \pmem, we inject input photographs directly into the autoregressive key-value (KV) cache, providing persistent access to the scene context (\cref{sec:method:pmem}). 
Our view-aware latent representation enables \pmem to be introduced at inference time without additional training and with minimal architectural modification. Specifically, LoRA adapts the backbone to view-shifted sequences, while \pmem integrates reference photographs and target views within the DiT's visual self-attention stream, retaining cross-attention solely for text-based semantic conditioning. Prior studies show that modality imbalance and asymmetric cross-modal interactions can weaken the cross-attention conditioning in diffusion transformers~\cite{lv2025taca,rahamim2026reccar}. These findings motivate our design to dedicate cross-attention exclusively to text alignment while processing reference photographs within visual self-attention. Equipped with \vacodec and \taurope, \ours can effectively accommodate reference photographs as additional visual context across viewpoint discontinuities, allowing reference anchoring to emerge naturally without requiring a separate LoRA tuning for the cross-attention layers.
 

\subsection{View-Aware Latent Representation}
\label{sec:method:representation}
\begin{figure}[t]
\centering
\includegraphics[width=\columnwidth]{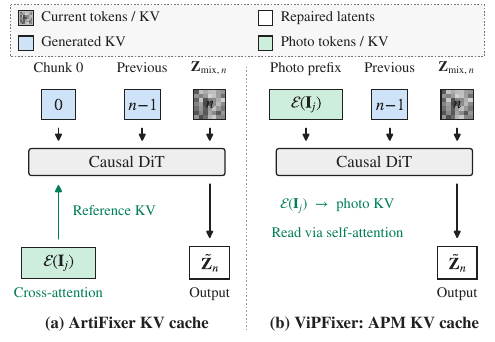}
\caption{\textbf{Reference-view anchoring through cross-attention or \pmem.} (a) \af retains its first generated chunk (chunk~$0$) and the previous chunk~$n-1$, while reading the independently encoded photos $\mathcal{E}(\mathbf{I}_j)$ through reference cross-attention. (b) In contrast, \pmem retains $\mathcal{E}(\mathbf{I}_j)$ in the photo prefix alongside the previous chunk~$n-1$ to denoise the current chunk.}
\label{fig:apm_kv}
\end{figure}

\paragraph{View-adaptive VAE coding.}
\label{sec:method:codec}
Wan's causal VAE maps the first frame to one latent and each subsequent block of four new frames to another~\cite{wan2025wan}.
Across a view shift between two adjacent cameras in $\{\mathbf{M}^\text{tgt}_i\}$, a single latent frame can mix discontinuous observations. Thus, we adapt group-wise VAE processing~\cite{wang2025multishotmaster} to encode the sequence $\{\mathbf{x}_i\}$, initiating a new group whenever the view shift $\delta(\mathbf{M}^{\text{tgt}}_{i-1},\mathbf{M}^{\text{tgt}}_i)$ exceeds a threshold $\delta_{\min}$.
Inspired by the multi-view baseline angle in~\cite{yao2018mvsnet} and keyframe selection in~\cite{engel2014lsdslam}, we quantify the view shift between two cameras $\mathbf{M}_u$ and $\mathbf{M}_v$ using the magnitude of their relative transformation, combining both rotation and translation in degrees as:
\begin{equation}
\scalebox{0.9}{$\displaystyle
\begin{aligned}
\delta(\mathbf{M}_u,\mathbf{M}_v,D_u,D_v) =\sqrt{\lambda\,\theta^{2}+(1-\lambda)\,\phi^{2}},\\
\theta = (180/\pi)\arccos\!\big((\operatorname{tr}[\mathbf{R}_u^{\top}\mathbf{R}_v]-1)/2\big),\\
\phi = (360/\pi)\arctan\!\big(\lVert\mathbf{o}_v-\mathbf{o}_u\rVert_2/(D_v+D_u)\big),
\end{aligned}$}
\label{eq:view_shift}
\end{equation}

\noindent where $\lambda\in[0,1]$ balances rotation and translation, $\theta$ denotes the relative rotation angle, and $\phi$ represents the parallax angle subtended by the baseline between the two cameras at the average scene depth $(D_v+D_u)/2$. $D_u$ is the median depth value obtained by rasterizing the depth map of $\mathcal{G}$ onto $\mathbf{M}_u$. The encoder $\mathcal{E}$ independently maps each camera group $g$ into a corresponding group of latent frames, whose first index is denoted by $f_g$. We index groups from $g=0$, with $f_0=0$. After repair, the decoder $\mathcal{D}$ decodes each latent group independently.

\paragraph{View-Shift-RoPE (VSRoPE).}
\label{sec:method:taurope}
Group-wise encoding prevents cross-boundary mixing, but adjacent latent frames still maintain a temporal distance of $b-a=1$ in \cref{eq:rope}, regardless of any viewpoint change.
\taurope instead modifies the temporal axis of 3D RoPE. 
We first measure the view shift $d_a$ between consecutive latent frames as:
\begin{equation}
\scalebox{1.0}{$\displaystyle
d_a=\begin{cases}
\delta\big(\bar{\mathbf{M}}_{a-1},\bar{\mathbf{M}}_a, \bar{D}_{a-1},\bar{D}_{a}\big), & a=f_g,\quad g\ge1,\\
0, & \text{otherwise},
\end{cases}$}
\label{eq:view_change}
\end{equation}
where $\bar{\mathbf{M}}_a$ is the averaged camera pose corresponding to the frame poses of the latent frame at $a$. $\bar{D}_{a}$ is the average of the median depth values of each frame within the same latent frame. $d_a$ increases with both the rotation and translation shifts.
Within transformer block $\ell$, we accumulate these changes into temporal positions as:
\begin{equation}
\tau_0^{(\ell)}=0,\qquad
\tau_a^{(\ell)}=\tau_{a-1}^{(\ell)}+1+
J\tanh\!\big(\lvert\beta^{(\ell)}\rvert d_a/J\big),
\label{eq:tau}
\end{equation}
where $\beta^{(\ell)}$ is a learnable scalar and $J$ bounds the magnitude of the additional step. The learned coordinates preserve unit steps within a camera group while generally increasing separation at view shifts (\cref{fig:method}). We modify the 3D RoPE by replacing $b-a$ in \cref{eq:rope} with $\tau_b^{(\ell)}-\tau_a^{(\ell)}$.
Thus, \vacodec can determine which frames share a latent representation, whereas \taurope can adjust how those latents are positioned in attention.

\subsection{Anchored Photographic Memory (APM)}
\label{sec:method:pmem}
\cref{fig:apm_kv} shows the structural comparison of our APM and the baseline's autoregressive pipeline~\cite{delutio2026artifixer}. We disable the reference-image cross-attention branch of ArtiFixer and instead inject the input photos into the causal DiT's KV cache, treating them as persistent memory. Each photo $\mathbf{I}_j$ is encoded independently as a single-frame group alongside its camera $\mathbf{M}^{\text{ctx}}_j$, and the resulting reference latents are prepended to the rollout as a \emph{photo prefix}. This prefix is processed once and remains cached throughout the entire rollout. Consequently, every generated chunk attends to the photo prefix alongside the previous chunk and its own tokens. Finally, we add a constant bias $\gamma$ to the photo-key attention logits $s_{\mathbf{p}\mathbf{p}'}$ in \cref{eq:rope} before softmax normalization, increasing their attention weight.

\subsection{Training Strategy}
\label{sec:method:training}
\ours is trained on top of the released ArtiFixer checkpoint, whose weights remain frozen, following ArtiFixer's data preparation and third distillation stage.
Rather than updating the full model, we train rank-64 LoRA adapters~\cite{hu2022lora} jointly with $\beta^{(\ell)}$ of \taurope (\cref{eq:tau}).
Implementation details are provided in the \textit{supplementary material}.\looseness=-1

\section{Experiments}
\label{sec:exp}

\providecommand{\pend}{{\color{red}pend.}}
\begin{table*}[t]
\caption{\textbf{Flexible Target Camera Trajectory Rollouts.} The results consist of average metrics for both view-shift and long-horizon revisits benchmarks. First-visit agreement is omitted for deterministic per-image methods (3DGUT and Difix). \textbf{Bold} marks the best reported score in each column.}
\label{tab:jump}
\centering
\footnotesize
\renewcommand{\arraystretch}{0.92}
\setlength{\tabcolsep}{1.8pt}
\resizebox{\linewidth}{!}{\begin{tabular}{@{}l c cccc cccc cccc ccc@{}}
\toprule
 & & \multicolumn{8}{c}{View-shift} & \multicolumn{7}{c}{Long-horizon revisits} \\
\cmidrule(lr){3-10}\cmidrule(l){11-17}
 & Time & \multicolumn{4}{c}{All frames} & \multicolumn{4}{c}{Transition frames} & \multicolumn{4}{c}{Ground truth} & \multicolumn{3}{c}{First visit} \\
\cmidrule(lr){3-6}\cmidrule(lr){7-10}\cmidrule(lr){11-14}\cmidrule(l){15-17}
Method & (s)\dn & PSNR\up & SSIM\up & LPIPS\dn & FID\dn & PSNR\up & SSIM\up & LPIPS\dn & FID\dn & PSNR\up & SSIM\up & LPIPS\dn & FID\dn & PSNR\up & SSIM\up & LPIPS\dn \\
\midrule
3DGUT (CVPR'25)~\cite{wu20253dgut} & -- & 13.80 & 0.472 & 0.503 & 145.68 & 14.79 & 0.504 & 0.473 & 166.63 & 16.31 & 0.555 & 0.409 & 91.74 & -- & -- & -- \\
Difix (CVPR'25)~\cite{wu2025difix3d} & 0.37 & 14.26 & 0.472 & 0.395 & 51.27 & 15.16 & 0.498 & 0.369 & 70.45 & 16.65 & 0.558 & 0.329 & 22.94 & -- & -- & -- \\
3DGS-Enhancer (NeurIPS'24)~\cite{liu2024gs_enhancer} & 3.5 & 14.02 & 0.488 & 0.522 & 116.48 & 14.76 & 0.509 & 0.501 & 147.43 & 16.59 & 0.575 & 0.428 & 59.31 & 21.18 & \textbf{0.758} & 0.251 \\
GEN3C (CVPR'25)~\cite{ren2025gen3c} & 1.2 & 11.56 & 0.345 & 0.681 & 109.05 & 11.62 & 0.345 & 0.691 & 150.08 & 12.31 & 0.393 & 0.642 & 87.03 & 11.58 & 0.405 & 0.629 \\
GSFixer (ICML'26)~\cite{yin2026gsfixer} & 4.4 & 12.48 & 0.389 & 0.574 & 66.80 & 12.39 & 0.384 & 0.589 & 100.02 & 14.01 & 0.450 & 0.492 & 27.41 & 13.18 & 0.431 & 0.525 \\
FixAnything (ECCV'26)~\cite{vuong2026fixanything} & 0.78 & 13.95 & 0.448 & 0.527 & 61.27 & 13.93 & 0.447 & 0.543 & 89.93 & 16.01 & 0.525 & 0.422 & 24.94 & 15.76 & 0.549 & 0.445 \\

\af (SIGGRAPH'26)~\cite{delutio2026artifixer} & \textbf{0.32} & 17.73 & 0.580 & 0.337 & 33.40 & 18.03 & 0.583 & 0.350 & 52.76 & 19.77 & 0.645 & 0.252 & 13.00 & 21.45 & 0.721 & 0.203 \\
\textbf{\vipfixer (Ours)} & 0.46 & \textbf{18.35} & \textbf{0.587} & \textbf{0.278} & \textbf{29.30} & \textbf{18.93} & \textbf{0.616} & \textbf{0.253} & \textbf{45.68} & \textbf{20.59} & \textbf{0.664} & \textbf{0.211} & \textbf{10.65} & \textbf{23.50} & {0.757} & \textbf{0.145} \\
\bottomrule
\end{tabular}}
\end{table*}

We first evaluate \vipfixer under camera trajectories involving view shifts and long-horizon revisits (\cref{sec:exp:new}) on the DL3DV dataset ~\cite{ling2024dl3dv}. Then, we follow ArtiFixer's established artifact-removal and sparse-view completion protocols (\cref{sec:exp:af}) on DL3DV and the unseen Nerfbusters~\cite{warburg2023nerfbusters}. Following~\cite{delutio2026artifixer}, all baselines are evaluated using their standard protocols, and their outputs are subsequently resized to a common resolution of $540\times960$ on DL3DV and $960\times540$ or $960\times720$ on Nerfbusters for computing metrics. For a fair comparison, inference latency is measured across all baselines at the same image resolution over identical 53-frame sequences.
Finally, the ablation study validate \vacodec, \taurope, and \pmem (\cref{sec:exp:abl}).

\subsection{Flexible Target Camera Trajectory Rollouts}
\label{sec:exp:new}
We test two aspects of camera-path flexibility: adaptation to abrupt viewpoint changes and consistency when revisiting views for long-horizon inference.

\subsubsection{View Shifts}
\label{sec:exp:shifts}

\paragraph{Protocols.}
The view-shift benchmark rearranges held-out target views to construct two camera trajectories for each of the 26 DL3DV scenes, resulting in 52 test sequences. Each sequence contains one to five view shifts, with relative camera rotation angles ranging from $10.0^\circ$ to $180^\circ$ and translation parallax angles from $6^\circ$ to $90^\circ$, yielding 153 view shifts in total.
We define the first frame after each view shift as a \emph{transition frame}.
We evaluate all frames and transition frames separately to assess overall repair quality following abrupt viewpoint changes. We compare our approach against the image-based Difix model~\cite{wu2025difix3d} and the video-based methods, including 3DGS-Enhancer~\cite{liu2024gs_enhancer}, GEN3C~\cite{ren2025gen3c}, GSFixer~\cite{yin2026gsfixer}, FixAnything~\cite{vuong2026fixanything}, and ArtiFixer~\cite{delutio2026artifixer}. For evaluation metrics, we adopt full-image PSNR, SSIM~\cite{wang2004ssim}, LPIPS~\cite{zhang2018lpips}, and FID~\cite{heusel2017fid}.

\begin{figure*}[t]
\centering
\includegraphics[width=\textwidth]{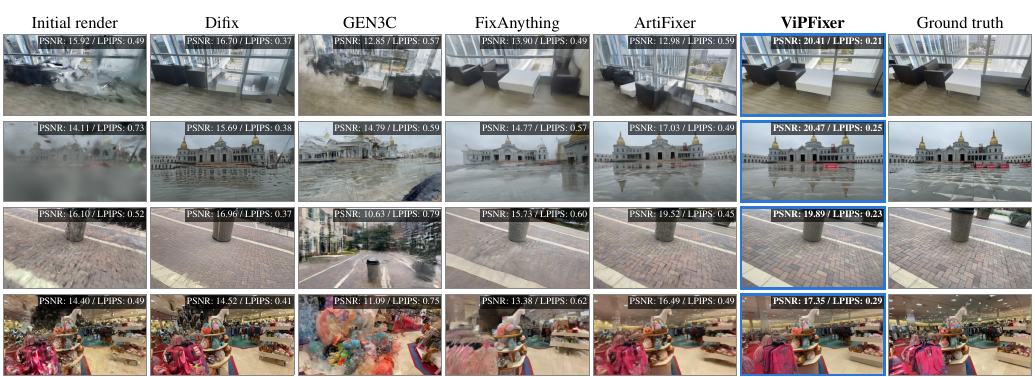}
\caption{\textbf{Qualitative results.} \vipfixer removes rendering artifacts while better preserving scene structure and detail. Overlaid PSNR and LPIPS are full-frame scores for the displayed output. The first two examples illustrate the unreliable 3D geometry generations of prior works. The last two examples show \vipfixer's capability of preserving the detailed texture, resulting in better perceptual scores.}
\label{fig:qual}
\end{figure*}

\paragraph{Results.}
\cref{tab:jump} shows the quantitative performance on our Flexible Target Camera Trajectory Rollouts benchmark. At the frame transitions, \vipfixer raises PSNR from 18.03 to 18.93\,dB and reduces LPIPS from 0.350 to 0.253 compared to the baseline ArtiFixer~\cite{delutio2026artifixer}, while the FID decreases from 52.76 to 45.68.
The PSNR gain across all frames is 0.62\,dB, and the perceptual metric LPIPS improves by 17.5\%.
These gains demonstrate our robustness and superiority in abrupt view-shift generation, emphasizing the improvements in 3D consistency.
\cref{fig:qual}'s first two examples further illustrate how these improvements manifest in the repaired images.
\vipfixer recovers cleaner "furniture" and "building facades", aligning with the ground truth geometry.
These comparisons also distinguish plausible appearance from true fidelity to the requested view: some outputs from existing baselines appear cleaner than the render but alter the scene layout or retain distorted details.
In these examples, \vipfixer improves both structure and appearance, which is consistent with the PSNR and LPIPS gains reported in \cref{tab:jump}.

\newcommand{\pub}[1]{#1}
\providecommand{\pend}{{\color{red}pend.}}
\newcommand{\ra}{$^\dagger$}
\begin{table*}[t]
\caption{\textbf{Continuous Target Camera Trajectory Rollouts.} We follow the exact protocols for artifact removal and sparse-view completion on DL3DV and Nerfbusters  from~\cite{delutio2026artifixer}. \na{} denotes unreported values omitted as they require per-scene optimization of the 3D Gaussians. }
\label{tab:main}
\centering
\footnotesize
\renewcommand{\arraystretch}{0.92}
\setlength{\tabcolsep}{2.6pt}
\resizebox{\linewidth}{!}{\begin{tabular}{@{}l c cccc cccc cccc@{}}
\toprule
 & & \multicolumn{8}{c}{Artifact removal} & \multicolumn{4}{c}{Sparse-view completion} \\
\cmidrule(lr){3-10}\cmidrule(l){11-14}
 & Time & \multicolumn{4}{c}{Nerfbusters~\cite{warburg2023nerfbusters}} & \multicolumn{4}{c}{DL3DV~\cite{ling2024dl3dv}} & \multicolumn{4}{c}{DL3DV} \\
\cmidrule(lr){3-6}\cmidrule(lr){7-10}\cmidrule(l){11-14}
Method & (s)\dn & mPSNR\up & mSSIM\up & mLPIPS\dn & FID\dn & mPSNR\up & mSSIM\up & mLPIPS\dn & FID\dn & PSNR\up & SSIM\up & LPIPS\dn & FID\dn \\
\midrule
\pub{3DGUT (CVPR'25)~\cite{wu20253dgut}} & \na & \pub{17.76} & \pub{0.665} & \pub{0.327} & \pub{107.50} & \pub{16.76} & \pub{0.596} & \pub{0.366} & \pub{95.49} & \pub{16.12} & \pub{0.537} & \pub{0.445} & \pub{92.94} \\
\pub{Difix3D (Nerfacto) (CVPR'25)~\cite{wu2025difix3d}} & \na & \pub{18.08} & \pub{0.653} & \pub{0.328} & \pub{63.77} & \pub{17.80} & \pub{0.596} & \pub{0.327} & \pub{50.79} & \pub{14.16} & \pub{0.453} & \pub{0.545} & \pub{74.59} \\
\pub{Difix3D (3DGS) (CVPR'25)~\cite{wu2025difix3d}} & \na & \pub{18.14} & \pub{0.682} & \pub{0.287} & \pub{51.34} & \pub{17.80} & \pub{0.598} & \pub{0.314} & \pub{50.45} & \pub{16.60} & \pub{0.599} & \pub{0.405} & \pub{52.70} \\
3DGS-Enhancer (NeurIPS'24)~\cite{liu2024gs_enhancer} & \pub{3.5} & \pub{17.76} & \pub{0.656} & \pub{0.380} & \pub{99.13} & \pub{16.67} & \pub{0.599} & \pub{0.386} & \pub{78.09} & \pub{16.52} & \pub{0.565} & \pub{0.437} & \pub{60.99} \\
\pub{GEN3C (CVPR'25)~\cite{ren2025gen3c}} & \pub{1.2} & \pub{13.63} & \pub{0.550} & \pub{0.520} & \pub{104.84} & \pub{13.39} & \pub{0.471} & \pub{0.524} & \pub{76.68} & \pub{15.50} & \pub{0.491} & \pub{0.476} & \pub{68.36} \\

\pub{GSFixer (ICML'26)~\cite{yin2026gsfixer}} & \pub{4.4} & \pub{15.65} & \pub{0.575} & \pub{0.435} & \pub{73.32} & \pub{14.97} & \pub{0.529} & \pub{0.405} & \pub{45.01} & \pub{15.82} & \pub{0.516} & \pub{0.434} & \pub{24.24} \\
\pub{FixAnything (ECCV'26)~\cite{vuong2026fixanything}} & \pub{0.78} & \pub{16.36} & \pub{0.595} & \pub{0.388} & \pub{60.77} & \pub{15.97} & \pub{0.560} & \pub{0.383} & \pub{39.40} & \pub{17.42} & \pub{0.567} & \pub{0.389} & \pub{20.23} \\

\af (SIGGRAPH'26)~\cite{delutio2026artifixer} & 0.32 & 19.83 & 0.701 & 0.254 & 37.78 & 19.73 & \textbf{0.672} & 0.231 & 20.85 & 19.75 & 0.643 & 0.303 & 12.22 \\

\midrule
\textbf{\vipfixer (Ours)} & \textbf{0.30} & \textbf{21.15} & \textbf{0.706} & \textbf{0.214} & \textbf{28.22} & \textbf{20.03} & 0.669 & \textbf{0.215} & \textbf{18.36} & \textbf{20.43} & \textbf{0.656} & \textbf{0.287} & \textbf{10.67} \\
\bottomrule
\end{tabular}}
\end{table*}

\begin{figure*}[t]
\centering
\includegraphics[width=\textwidth]{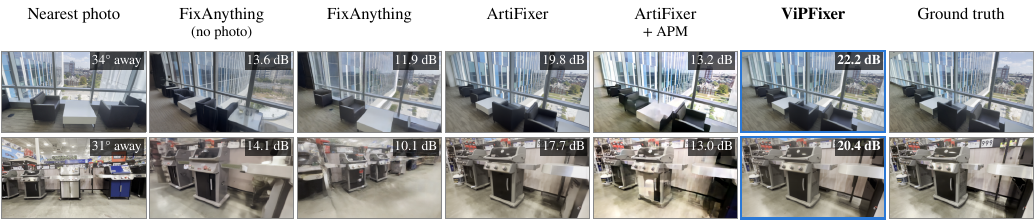}
\caption{\textbf{Reference photo anchoring can degrade target-view fidelity.} When the reference photo is far from the target view, FixAnything's clean-photo conditioning alters the target layout, whereas directly adding \pmem to \af introduces structural and brightness artifacts.}
\label{fig:pmemfirst}
\end{figure*}

\providecommand{\pend}{{\color{red}pend.}}
\begin{table*}[t]
\caption{\textbf{Ablation Study.} Artifact removal follows the protocol of \cref{tab:main}; view-shift follows the transition-frame protocol of \cref{tab:jump}.}
\label{tab:ablation}
\centering
\footnotesize
\renewcommand{\arraystretch}{0.92}
\setlength{\tabcolsep}{4pt}
\begin{tabular}{@{}clllc cccc cccc@{}}
\toprule
 & & & & & \multicolumn{4}{c}{Artifact removal} & \multicolumn{4}{c}{View-shift} \\
\cmidrule(lr){6-9}\cmidrule(l){10-13}
Variant & Codec & Position & KV Mem & Ref.\ cross-attn. & \psnrc\up & mSSIM\up & \lpipsc\dn & FID\dn & PSNR\up & SSIM\up & LPIPS\dn & FID\dn \\
\midrule
(a) & native & 3D RoPE & \af & \checkmark & 19.73 & \textbf{0.672} & 0.231 & 20.85 & 18.03 & 0.583 & 0.350 & 52.76 \\
(b) & native & 3D RoPE & \af & $\times$ & 19.77 & 0.670 & 0.241 & 19.36 & 18.04 & 0.581 & 0.339 & 52.57 \\
(c) & native & 3D RoPE & \pmem & \checkmark & 19.73 & 0.668 & 0.234 & 19.00 & 18.12 & 0.580 & 0.327 & 50.19 \\
\midrule
(d) & VA & none & \af & \checkmark & 16.51 & 0.616 & 0.369 & 72.46 & 14.79 & 0.549 & 0.427 & 113.09 \\
(e) & VA & 3D RoPE & \af & \checkmark & 17.68 & 0.609 & 0.325 & 43.96 & 17.59 & 0.566 & 0.366 & 71.47 \\
(f) & VA & ReRoPE & \af & \checkmark & 18.55 & 0.660 & 0.259 & 27.21 & 18.23 & 0.598 & 0.299 & 51.12 \\
(g) & native & \vsrope & \af & \checkmark & 19.61 & 0.661 & 0.228 & 18.47 & 18.15 & 0.576 & 0.307 & 47.54 \\
(h) & VA & \vsrope & \af & \checkmark & 19.61 & 0.661 & 0.228 & 18.51 & 18.50 & 0.593 & 0.270 & 46.34 \\
(i) \textbf{Ours} & VA & \vsrope & \pmem & $\times$ & \textbf{20.03} & 0.669 & \textbf{0.215} & \textbf{18.36} & \textbf{18.93} & \textbf{0.616} & \textbf{0.253} & \textbf{45.68} \\
\bottomrule
\end{tabular}
\end{table*}

\subsubsection{Long-Horizon Revisits}
\label{sec:exp:revisit}

\paragraph{Protocols.}
In this experiment, we construct a trajectory rollout exceeding 500 frames for each of the 28 DL3DV scenes. The trajectory consists of 25 warm-up frames, followed by multiple segments of continuous target views, which are then randomly shuffled and revisited. Note that the same segment is revisited only after at least 85 frames. Warm-up views are never revisited to isolate the first-chunk cache effect of ArtiFixer from the evaluation. We compare the generated results against both the ground truth and their first-visit generation to verify 3D consistency across long-horizon rollouts.

\paragraph{Results.}
As also shown in \cref{tab:jump}, \vipfixer achieves higher revisit PSNR and lower revisit LPIPS than the other evaluated methods. FixAnything~\cite{vuong2026fixanything}, GSFixer~\cite{yin2026gsfixer}, and 3DGS-Enhancer~\cite{liu2024gs_enhancer} process independent windows in our evaluation, whereas GEN3C\cite{ren2025gen3c} follows its released multiview continuation procedure, conditioning each window on the previous final frame and a fixed photo-derived 3D cache. Despite achieving strong revisit performance, 3DGS-Enhancer performs poorly on ground-truth evaluation, demonstrating that the baseline can be consistent yet unreliable. Compared directly against the ArtiFixer baseline, our \vipfixer raises PSNR from 19.77 to 20.59\,dB, reduces LPIPS from 0.252 to 0.211, and decreases FID from 13.00 to 10.65 against the ground truth, thanks to the improved reference-image injection.
Its outputs at re-visited camera positions also exhibit closer agreement: PSNR against the long-time visited views rises from 21.45 to 23.50\,dB, while LPIPS falls from 0.203 to 0.145. Together with the view-shift results, these metrics support the effectiveness of \vipfixer under flexible camera trajectories.

\subsection{Continuous Target Camera Trajectory Rollouts}
\label{sec:exp:af}

\paragraph{Protocols.}
We follow \af's evaluation protocols for artifact removal on Nerfbusters and DL3DV, and for sparse-view completion on DL3DV. Sparse-view completion uses full-image PSNR, SSIM~\cite{wang2004ssim}, LPIPS~\cite{zhang2018lpips} and FID~\cite{heusel2017fid}. Artifact removal uses the released visibility masks to compute mPSNR, mSSIM, and mLPIPS, analogous to the co-visibility-masked evaluation used in ~\cite{gao2022dycheck, bui2025moblurf}. We reuse the sparse-view completion results from the official ArtiFixer and rerun the missing benchmark for GEN3C, GSFixer, FixAnything, and 3DGS-Enhancer.

\paragraph{Results.}
\cref{tab:main} shows that although designed for flexible camera trajectories, \vipfixer also improves repair performance on established continuous-path benchmarks.
It achieves the best PSNR, LPIPS, and FID among the listed methods across all three benchmarks. Notably, \vipfixer strongly improves performance on the unseen Nerfbusters dataset, yielding over a 1.3\,dB improvement in PSNR and a nearly 10-point decrease in FID. These results demonstrate that our model, equipped with view-aware latent representations and reference-image grounding via anchored photographic memory, also benefits conventional reconstruction repair. Furthermore, on smooth trajectories without adaptive group creation, \vipfixer has faster inference latency, thanks to removing the cross-attention route.

\subsection{Ablation Study}
\label{sec:exp:abl}

\paragraph{Protocols.}
\cref{tab:ablation} ablates the image encoding (codec), latent frame's positional embedding (position), KV memory, and reference cross-attention (Ref.cross-attn).
The metrics follow the artifact-removal protocol of \cref{tab:main}, while the view-shift columns follow the transition-frame protocol of \cref{tab:jump} on the DL3DV dataset.
Variants (d), (e), (f), (g), and (h) are trained using the same protocol and utilize ArtiFixer's KV cache with reference cross-attention enabled. Our final model, variant (i), equipped with APM, is a training-free modification of variant (h), which illustrates that our view-aware latent representation also facilitates the use of reference images within APM. In this ablation study, we examine the effectiveness of each component, including \vacodec, \taurope, and \pmem. We also disable the reference-image cross-attention to analyze its impact on quantitative performance. Finally, we discuss the use of input photo memory in the recent FixAnything~\cite{vuong2026fixanything} and ArtiFixer~\cite{delutio2026artifixer} models.

\paragraph{View-Aware Latent Representation.}
We isolate the effect of \taurope by comparing variants (d), (e), (f), and (h).
Models without a temporal position code (d) or with standard 3D RoPE (e) underperform both ReRoPE~\cite{li2026rerope} (f) and \taurope (h). Against ReRoPE (variant (f)), \taurope substantially improves \psnrc from 18.55 to 19.61\,dB on the standard artifact-removal benchmark and PSNR from 18.23 to 18.50\,dB at transitions.
This shows that \taurope not only handles view shifts better but also preserves strong results on smooth trajectories. Variant (e) shows that \vacodec alone degrades performance relative to variant (a); however, when combined with our \taurope, it provides complementary gains under view shifts (variants (g) and (h)). Overall, our model without \pmem (h) outperforms the baseline~\cite{delutio2026artifixer} (a) across every metric on the view-shift benchmark and slightly improves LPIPS on smooth trajectories with only a minor structural performance trade-off, demonstrating the effectiveness of our view-aware latent representation.

\paragraph{Anchored Photographic Memory.}
A comparison between variants (i) and (h) illustrates the contribution of \pmem, which improves variant (h)'s performance across all metrics and enables our framework to outperform the baseline \af on the original smooth-trajectory benchmark. As shown in the last two examples of~\cref{fig:qual}, \pmem helps \vipfixer reconstruct detailed textures, displaying sharper scene structures without implausible hallucinations, which translates into lower LPIPS scores. Variant (b) supports our hypothesis on modality imbalance and asymmetric cross-modal interactions, showing that simply disabling reference-image cross-attention slightly improves baseline scores on several metrics. However, directly adding \pmem to \af (variant (c) and \cref{fig:pmemfirst}) does not consistently improve performance, as the baseline cannot accommodate discontinuities in the self-attention KV-cache readout (\cref{fig:pmemfirst}). We observe a similar limitation in FixAnything~\cite{vuong2026fixanything}, which also concatenates reference frames into self-attention for scene context, but assumes temporal continuity between input and target views. \cref{fig:pmemfirst} shows that when the nearest reference image is distant from the target view, photo concatenation in FixAnything degrades results (FixAnything vs.\ FixAnything without photos). Overall, these findings confirm that \pmem provides effective scene-context anchoring and is naturally enabled by our view-aware latent representation.

\section{Conclusion}
\label{sec:conclusion}


Prior video-based 3DGS fixers inherit the temporal smoothness prior of pretrained video diffusion models, which breaks down when evaluation trajectories or sparse reference views violate continuous camera motion. Moreover, they lack effective visual anchoring to the input images, consequently underperforming across both standard smooth trajectories and our diagnostic view-shift benchmark. In contrast, \vipfixer reconciles video priors with 3D view discontinuities and strengthens scene-context anchoring, achieving state-of-the-art repair across both smooth and abrupt camera paths. Our three core designs,\vacodec, \taurope, and \pmem, equip the video-based 3DGS fixers to handle view shifts at the latent, positional-token, and to improve visual anchoring via KV-cache, respectively. Together, they drastically reduce frame replication across transitions while anchoring long-horizon rendering to reference imagery, paving the way for robust, trajectory-agnostic 3DGS repair.

\section{Acknowledgement}
This work was supported by Institute of Information \& communications Technology Planning \& Evaluation (IITP) grant funded by the Korean Government [Ministry of Science and ICT (Information and Communications Technology)] (Project Number: RS-2022-00144444, Project Title: Deep Learning Based Visual Representational Learning and Rendering of Static and Dynamic Scenes) and IITP (AI Computing Support Project for R\&D) grant funded by the Korea government(MSIT) (Project Number: RS-2026-25505492, Project Title: High-Performance Research AI Computing Infrastructure Support at the 2 PFLOPS Scale).
{
    \small
    \bibliographystyle{ieeenat_fullname}
    \bibliography{main}

@inproceedings{delutio2026artifixer,
    title={ArtiFixer: Enhancing and Extending 3D Reconstruction with Auto-Regressive Diffusion Models},
    author={de Lutio, Riccardo and Fischer, Tobias and Chang, Yen-Yu and Zhang, Yuxuan and
            Wu, Jay Zhangjie and Ren, Xuanchi and Shen, Tianchang and Tothova, Katarina and
            Gojcic, Zan and Turki, Haithem},
    booktitle={SIGGRAPH},
    year={2026}
}

@inproceedings{heusel2017fid,
 author = {Heusel, Martin and Ramsauer, Hubert and Unterthiner, Thomas and Nessler, Bernhard and Hochreiter, Sepp},
title = {GANs trained by a two time-scale update rule converge to a local nash equilibrium},
year = {2017},
booktitle = {NeurIPS},
}

@inproceedings{hu2022lora,
title={Lo{RA}: Low-Rank Adaptation of Large Language Models},
author={Edward J Hu and yelong shen and Phillip Wallis and Zeyuan Allen-Zhu and Yuanzhi Li and Shean Wang and Lu Wang and Weizhu Chen},
booktitle={ICLR},
year={2022},
}

@Article{kerbl20233dgs,
      author       = {Kerbl, Bernhard and Kopanas, Georgios and Leimk{\"u}hler, Thomas and Drettakis, George},
      title        = {3D Gaussian Splatting for Real-Time Radiance Field Rendering},
      journal      = {ACM Transactions on Graphics},
      year         = {2023},
}

@inproceedings{li2026rerope,
author = {Li, Chunyang and Yang, Yuanbo and Shao, Jiahao and Zhou, Hongyu and Schwarz, Katja and Liao, Yiyi},
title = {ReRoPE: Repurposing RoPE for Relative Camera Control},
year = {2026},
booktitle = {SIGGRAPH},
}

@inproceedings{ling2024dl3dv,
  title={Dl3dv-10k: A large-scale scene dataset for deep learning-based 3d vision},
  author={Ling, Lu and Sheng, Yichen and Tu, Zhi and Zhao, Wentian and Xin, Cheng and Wan, Kun and Yu, Lantao and Guo, Qianyu and Yu, Zixun and Lu, Yawen and others},
  booktitle={CVPR},
  year={2024}
}

@inproceedings{wei2025gsfix3d,
  title={Gsfix3d: Diffusion-guided repair of novel views in gaussian splatting},
  author={Wei, Jiaxin and Leutenegger, Stefan and Schaefer, Simon},
  booktitle={3DV},
  year={2026},
}

@inproceedings{ren2025gen3c,
    title={GEN3C: 3D-Informed World-Consistent Video Generation with Precise Camera Control},
    author={Ren, Xuanchi and Shen, Tianchang and Huang, Jiahui and Ling, Huan and
        Lu, Yifan and Nimier-David, Merlin and Müller, Thomas and Keller, Alexander and
        Fidler, Sanja and Gao, Jun},
    booktitle={CVPR},
    year={2025}
}

@article{su2024roformer,
author = {Su, Jianlin and Ahmed, Murtadha and Lu, Yu and Pan, Shengfeng and Bo, Wen and Liu, Yunfeng},
title = {RoFormer: Enhanced transformer with Rotary Position Embedding},
year = {2024},
journal = {Neurocomput.},
}

@article{wan2025wan,
      title={Wan: Open and Advanced Large-Scale Video Generative Models}, 
      author={Team Wan and Ang Wang and Baole Ai and Bin Wen and Chaojie Mao and Chen-Wei Xie and Di Chen and Feiwu Yu and Haiming Zhao and Jianxiao Yang and Jianyuan Zeng and Jiayu Wang and Jingfeng Zhang and Jingren Zhou and Jinkai Wang and Jixuan Chen and Kai Zhu and Kang Zhao and Keyu Yan and Lianghua Huang and Mengyang Feng and Ningyi Zhang and Pandeng Li and Pingyu Wu and Ruihang Chu and Ruili Feng and Shiwei Zhang and Siyang Sun and Tao Fang and Tianxing Wang and Tianyi Gui and Tingyu Weng and Tong Shen and Wei Lin and Wei Wang and Wei Wang and Wenmeng Zhou and Wente Wang and Wenting Shen and Wenyuan Yu and Xianzhong Shi and Xiaoming Huang and Xin Xu and Yan Kou and Yangyu Lv and Yifei Li and Yijing Liu and Yiming Wang and Yingya Zhang and Yitong Huang and Yong Li and You Wu and Yu Liu and Yulin Pan and Yun Zheng and Yuntao Hong and Yupeng Shi and Yutong Feng and Zeyinzi Jiang and Zhen Han and Zhi-Fan Wu and Ziyu Liu},
      journal = {arXiv preprint arXiv:2503.20314},
      year={2025}
}

@article{wang2004ssim,
  author={Zhou Wang and Bovik, A.C. and Sheikh, H.R. and Simoncelli, E.P.},
  journal={IEEE Transactions on Image Processing}, 
  title={Image quality assessment: from error visibility to structural similarity}, 
  year={2004}
}

@inproceedings{warburg2023nerfbusters,
  title = {Nerfbusters: Removing Ghostly Artifacts from Casually Captured NeRFs},
  booktitle = {ICCV},
  author = {Frederik Warburg* and Ethan Weber* and Matthew Tancik and Aleksander Hołyński and Angjoo Kanazawa},
  year = {2023},
}

@inproceedings{wu20253dgut,
    title={3DGUT: Enabling Distorted Cameras and Secondary Rays in Gaussian Splatting},
    author={Wu, Qi and Martinez Esturo, Janick and Mirzaei, Ashkan and Moenne-Loccoz, Nicolas and Gojcic, Zan},
    booktitle={CVPR},
    year={2025}
}

@inproceedings{wu2025difix3d,
  title={DIFIX3D+: Improving 3D Reconstructions with Single-Step Diffusion Models},
  author={Wu, Jay Zhangjie and Zhang, Yuxuan and Turki, Haithem and Ren, Xuanchi and Gao, Jun and Shou, Mike Zheng and Fidler, Sanja and Gojcic, Zan and Ling, Huan},
  booktitle={CVPR},
  year={2025}
}

@inproceedings{wu2025genfusion,
    author = {Sibo Wu and Congrong Xu and Binbin Huang and Geiger Andreas and Anpei Chen},
    title = {GenFusion: Closing the Loop between Reconstruction and Generation via Videos},
    booktitle = {CVPR},
    year = {2025}
}

@inproceedings{zhang2018lpips,
  title={The Unreasonable Effectiveness of Deep Features as a Perceptual Metric},
  author={Zhang, Richard and Isola, Phillip and Efros, Alexei A and Shechtman, Eli and Wang, Oliver},
  booktitle={CVPR},
  year={2018}
}

@inproceedings{zhou2023nerflix,
title={NeRFLiX: High-Quality Neural View Synthesis by Learning a Degradation-Driven Inter-viewpoint MiXer},
author={Zhou, Kun and Li, Wenbo and Wang, Yi and Hu, Tao and Jiang, Nianjuan and Han, Xiaoguang and Lu, Jiangbo},
booktitle={CVPR},
year={2023}
}

@article{roessle2023ganerf,
        title={GANeRF: Leveraging Discriminators to Optimize Neural Radiance Fields}, 
        author={Roessle, Barbara and M{\"u}ller, Norman and Porzi, Lorenzo and Bul{\`o}, Samuel Rota and Kontschieder, Peter and Nie{\ss}ner, Matthias},
        year = {2023},
        journal = {ACM Trans. Graph.},
}

@inproceedings{yin2026gsfixer,
  title={GSFixer: Improving 3D Gaussian Splatting with Reference-Guided Video Diffusion Priors},
  author={Yin, Xingyilang and Zhang, Qi and Chang, Jiahao and Feng, Ying and Fan, Qingnan and Yang, Xi and Pun, Chi-Man and Zhang, Huaqi and Cun, Xiaodong},
  booktitle={ICML},
  year={2026}
}

@inproceedings{vuong2026fixanything,
  title     = {FixAnything: 3D-Consistent Rendering Refinement via Video Generative Priors},
  author    = {Vuong, Khiem and Ramanan, Deva and Narasimhan, Srinivasa},
  booktitle = {ECCV},
  year      = {2026}
}

@inproceedings{wang2025multishotmaster,
  title={MultiShotMaster: A Controllable Multi-Shot Video Generation Framework},
  author={Wang, Qinghe and Shi, Xiaoyu and Li, Baolu and Bian, Weikang and Liu, Quande and Lu, Huchuan and Wang, Xintao and Wan, Pengfei and Gai, Kun and Jia, Xu},
  booktitle={CVPR},
  year={2026}
}

@inproceedings{engel2014lsdslam,
author="Engel, Jakob
and Sch{\"o}ps, Thomas
and Cremers, Daniel",
title="LSD-SLAM: Large-Scale Direct Monocular SLAM",
booktitle="ECCV",
year="2014",
}

@inproceedings{yao2018mvsnet,
  title={MVSNet: Depth Inference for Unstructured Multi-view Stereo},
  author={Yao, Yao and Luo, Zixin and Li, Shiwei and Fang, Tian and Quan, Long},
  booktitle={ECCV},
  year={2018}
}

@inproceedings{charatan2024pixelsplat,
      title={pixelSplat: 3D Gaussian Splats from Image Pairs for Scalable Generalizable 3D Reconstruction},
      author={David Charatan and Sizhe Li and Andrea Tagliasacchi and Vincent Sitzmann},
      year={2024},
      booktitle={CVPR},
}

@inproceedings{chen2024mvsplat,
    title   = {MVSplat: Efficient 3D Gaussian Splatting from Sparse Multi-View Images},
    author  = {Chen, Yuedong and Xu, Haofei and Zheng, Chuanxia and Zhuang, Bohan and Pollefeys, Marc and Geiger, Andreas and Cham, Tat-Jen and Cai, Jianfei},
    booktitle = {ECCV},
    year    = {2024},
}

@inproceedings{park2025splinegs,
    author    = {Park, Jongmin and Bui, Minh-Quan Viet and Bello, Juan Luis Gonzalez and Moon, Jaeho and Oh, Jihyong and Kim, Munchurl},
    title     = {SplineGS: Robust Motion-Adaptive Spline for Real-Time Dynamic 3D Gaussians from Monocular Video},
    booktitle = {CVPR},
    year      = {2025},
}

@inproceedings{bui2026mobgs,
      title={MoBGS: Motion Deblurring Dynamic 3D Gaussian Splatting for Blurry Monocular Video}, 
      author={Minh-Quan Viet Bui and Jongmin Park and Juan Luis Gonzalez Bello and Jaeho Moon and Jihyong Oh and Munchurl Kim},
        year = {2026},
      booktitle={AAAI},
}

@inproceedings{lei2025mosca,
  title={MoSca: Dynamic Gaussian Fusion from Casual Videos via 4D Motion Scaffolds},
  author={Lei, Jiahui and Weng, Yijia and Harley, Adam and Guibas, Leonidas and Daniilidis, Kostas},
  booktitle={CVPR},
  year={2025}
}

@inproceedings{park2026webspline,
  title     = {WebSpline: Structure-Informed Splines for Real-Time 3D Gaussians from Monocular Videos},
  author    = {Park, Jongmin and Yun, Jeonghwan and Bui, Minh-Quan Viet and Kim, Munchurl},
  booktitle = {NeurIPS},
  year      = {2026}
}

@inproceedings{wang2026worldtree,
title={WorldTree: Towards 4D Dynamic Worlds from Monocular Video using Tree-Chains},
author={Qisen Wang and Yifan Zhao and Jia Li},
booktitle={ICLR},
year={2026},
}

@inproceedings{park2026ecosplat,
      title={EcoSplat: Efficiency-controllable Feed-forward 3D Gaussian Splatting from Multi-view Images}, 
      author={Jongmin Park and Minh-Quan Viet Bui and Juan Luis Gonzalez Bello and Jaeho Moon and Jihyong Oh and Munchurl Kim},
        year = {2026},
      booktitle={CVPR},
}

@inproceedings{bui2026airsplat,
    title={AirSplat: Alignment and Rating for Robust Feed-Forward 3D Gaussian Splatting},
    author={Minh-Quan Viet Bui and Jaeho Moon and Munchurl Kim},
    booktitle={ECCV},
    year={2026}
}

@inproceedings{liu2024gs_enhancer,
  title = {3DGS-Enhancer: Enhancing Unbounded 3D Gaussian Splatting with View-Consistent 2D Diffusion Priors},
  author = {Liu, Xi and Zhou, Chaoyi and Huang, Siyu},
  booktitle = {NeurIPS},
  year = {2024}
}

@inproceedings{gao2022dycheck,
    title={Monocular Dynamic View Synthesis: A Reality Check},
    author={Gao, Hang and Li, Ruilong and Tulsiani, Shubham and Russell, Bryan and Kanazawa, Angjoo},
    booktitle={NeurIPS},
    year={2022},
}

@article{bui2025moblurf,
author={Bui, Minh-Quan Viet and Park, Jongmin and Oh, Jihyong and Kim, Munchurl},
      journal={IEEE Transactions on Pattern Analysis and Machine Intelligence}, 
      title={MoBluRF: Motion Deblurring Neural Radiance Fields for Blurry Monocular Video}, 
      year={2025}
}

@inproceedings{lv2025taca,
  author={Lv, Zhengyao and Pan, Tianlin and Si, Chenyang and Chen, Zhaoxi and Zuo, Wangmeng and Liu, Ziwei and Wong, Kwan-Yee K.},
  booktitle={ICCV}, 
  title={Rethinking Cross-Modal Interaction in Multimodal Diffusion Transformers}, 
  year={2025},
}

@misc{rahamim2026reccar,
      title={All modalities are equal, but video is more equal: Closing the Cross-Attention Gap in Joint Video Generation}, 
      author={Ohad Rahamim and Dvir Samuel and Idan Schwartz and Gal Chechik},
      year={2026},
      eprint={2609.27901},
      archivePrefix={arXiv},
      primaryClass={cs.CV},
}

@inproceedings{mildenhall2020nerf,
  title={NeRF: Representing Scenes as Neural Radiance Fields for View Synthesis},
  author={Ben Mildenhall and Pratul P. Srinivasan and Matthew Tancik and Jonathan T. Barron and Ravi Ramamoorthi and Ren Ng},
  year={2020},
  booktitle={ECCV},
}

@inproceedings{wang2023sparsenerf,
   author    = {Wang, Guangcong and Chen, Zhaoxi and Loy, Chen Change and Liu, Ziwei},
   title     = {SparseNeRF: Distilling Depth Ranking for Few-shot Novel View Synthesis},
   booktitle = {ICCV},   
   year      = {2023},
}

@inproceedings{li2024dngaussian,
  author={Li, Jiahe and Zhang, Jiawei and Bai, Xiao and Zheng, Jin and Ning, Xin and Zhou, Jun and Gu, Lin},
  booktitle={CVPR}, 
  title={DNGaussian: Optimizing Sparse-View 3D Gaussian Radiance Fields with Global-Local Depth Normalization}, 
  year={2024},
}

@inproceedings{turkulainen2025dnsplatter,
        title={DN-Splatter: Depth and Normal Priors for Gaussian Splatting and Meshing}, 
        author={Matias Turkulainen and Xuqian Ren and Iaroslav Melekhov and Otto Seiskari and Esa Rahtu and Juho Kannala},
        booktitle = {WACV},
        year={2025}
}

@inproceedings{xu2025depthsplat,
      title   = {DepthSplat: Connecting Gaussian Splatting and Depth},
      author  = {Xu, Haofei and Peng, Songyou and Wang, Fangjinhua and Blum, Hermann and Barath, Daniel and Geiger, Andreas and Pollefeys, Marc},
      booktitle={CVPR},
      year={2025}
}

@inproceedings{huang2025spfsplat,
      title={No Pose at All: Self-Supervised Pose-Free 3D Gaussian Splatting from Sparse Views},
      author={Huang, Ranran and Mikolajczyk, Krystian},
  booktitle = {ICCV},
  year = {2025},
}

@inproceedings{leroy2024mast3r,
      title={Grounding Image Matching in 3D with MASt3R}, 
      author={Vincent Leroy and Yohann Cabon and Jerome Revaud},
      booktitle = {ECCV},
      year = {2024}
}

@inproceedings{lin2025depthanything3,
title={Depth Anything 3: Recovering the Visual Space from Any Views},
author={Haotong Lin and Sili Chen and Jun Hao Liew and Donny Y. Chen and Zhenyu Li and Yang Zhao and Sida Peng and Hengkai Guo and Xiaowei Zhou and Guang Shi and Jiashi Feng and Bingyi Kang},
booktitle={ICLR},
year={2026},
}

@inproceedings{lu2026pid,
    title={PiD: Fast and High-Resolution Latent Decoding with Pixel Diffusion},
    author={Lu, Yifan and Wu, Qi and Wu, Jay Zhangjie and Wang, Zian and Ling, Huan and Fidler, Sanja and Ren, Xuanchi},
    booktitle={NeurIPS},
    year={2026}
}

@misc{blattmann2023svd,
      title={Stable Video Diffusion: Scaling Latent Video Diffusion Models to Large Datasets}, 
      author={Andreas Blattmann and Tim Dockhorn and Sumith Kulal and Daniel Mendelevitch and Maciej Kilian and Dominik Lorenz and Yam Levi and Zion English and Vikram Voleti and Adam Letts and Varun Jampani and Robin Rombach},
      year={2023},
      eprint={2311.15127},
      archivePrefix={arXiv},
      primaryClass={cs.CV},
}
}

\clearpage
\setcounter{dbltopnumber}{3}
\renewcommand{\dbltopfraction}{0.85}
\setcounter{page}{1}
\maketitlesupplementary
This supplementary document provides implementation details, additional evaluations, and interactive results that further support \vipfixer. Specifically, \cref{sec:supp:page} describes the offline project page and application demo included in the supplementary archive, comparing \af and \vipfixer on long trajectories with view shifts and revisits. \cref{sec:supp:train} details the training data, optimization stages, loss functions, and compute budget, alongside the KV-cache sampler and \taurope hyperparameters. In \cref{sec:supp:controls}, we compare \vipfixer against two \af-based alternatives, fine-tuning \af directly and restarting it at every view shift, and show that restarting generates inconsistent content in empty regions across views. \cref{sec:supp:nb} evaluates Nerfbusters without visibility masks, reporting full-image, covered-pixel, empty-pixel, and per-scene metrics. Finally, \cref{sec:supp:3d} distills the outputs of \vipfixer into 3DGUT primitives and compares the resulting model against the published \af{}3D.

\section{Demo}
\label{sec:supp:page}
The supplementary archive contains a self-contained project page, \texttt{project\_page/index.html}, which opens offline in a web browser, and the clip \texttt{app\_demo.mp4}.
It shows four long routes with revisits from DL3DV as synchronized videos of \af and \vipfixer with a slider between them, together with the input render. The timeline marks every view shift and the revisit part, and the smooth part before the first revisit is shown four times faster.
The page also plays \texttt{app\_demo.mp4}, a clip of a mock application in which a user draws camera paths on a top view of the reconstruction, and two windows show the repaired views of \af and \vipfixer along each path.
The clip pauses for 2\,s where \af replicates the previous view.
\section{Training Details}
\label{sec:supp:train}

We follow \af's distillation recipe~\cite{delutio2026artifixer}. Starting from the released checkpoint, we train rank-64 LoRA adapters~\cite{hu2022lora} on the transformer alongside the 40 scalar parameters $\beta^{(\ell)}$ of \taurope. Training clips consist of 53 frames rendered at held-out views of dense DL3DV~\cite{ling2024dl3dv} training reconstructions; roughly half are shuffled into two to nine segments, producing zero to nine view shifts, and all clips are encoded with \vacodec. The final loss $\mathcal{L}$ is formulated as
\begin{equation}
\mathcal{L}=\mathcal{L}_{\mathrm{sup}}+\lambda_{\mathrm{DMD}}\mathcal{L}_{\mathrm{DMD}}+\mathcal{L}_{\mathrm{anchor}}+0.1\,\mathcal{L}_{\mathrm{GAN}}.
\label{eq:trainingloss}
\end{equation}
Here, $\mathcal{L}_{\mathrm{sup}}$ combines latent-space velocity regression with image-space losses. The loss in image-space (over decoded predictions $\hat{\mathbf{x}}_i$) is composed of the covered-pixel mean L1 (weight $0.4465$) and the spatial LPIPS (weight $0.61$), where the latter sums its covered-pixel mean and half of its full-image mean. 
Both image losses compare $\hat{\mathbf{x}}_i$ against ground truth at the same target index $i$, with coverage thresholded from $\mathbf{O}_i$ at $0.5$. The regularization term $\mathcal{L}_{\mathrm{anchor}}$ computes the mean squared error between the student's and frozen \af's denoised \emph{latent} estimates under identical noise on clips without view shifts, operating purely in latent space rather than RGB. Meanwhile, $\mathcal{L}_{\mathrm{DMD}}$ and $\mathcal{L}_{\mathrm{GAN}}$ operate on re-noised clean-latent estimates, with $\lambda_{\mathrm{DMD}}$ determined dynamically via gradient-norm balancing. Decoded image losses invert latent normalization prior to applying the VAE decoder $\mathcal{D}$, keeping the latent and image domains strictly separated throughout \cref{eq:trainingloss}. We use a learning rate of $5\times10^{-5}$ for the LoRA adapters and $10^{-3}$ for $\beta^{(\ell)}$. The training is conducted on 2 B200 GPUs, requiring approximately 50 GPU-hours in total within 2000 iterations.
\begin{table*}[!t]
\centering
\small
\setlength{\tabcolsep}{5pt}
\begin{tabular}{@{}l ccc ccc@{}}
\toprule
 & \multicolumn{3}{c}{All frames} & \multicolumn{3}{c}{Transition frames} \\
\cmidrule(lr){2-4}\cmidrule(l){5-7}
Method & PSNR\up & LPIPS\dn & FID\dn & PSNR\up & LPIPS\dn & FID\dn \\
\midrule
\af & 17.73 & 0.337 & 33.40 & 18.03 & 0.350 & 52.76 \\
\af + restarting at every view shift & 17.84 & 0.324 & 33.58 & 18.54 & 0.300 & 51.86 \\
\af + adapter trained on view-shift clips & 17.50 & 0.338 & 39.28 & 17.88 & 0.343 & 59.86 \\
\midrule
\vipfixer & \textbf{18.35} & \textbf{0.278} & \textbf{29.30} & \textbf{18.93} & \textbf{0.253} & \textbf{45.68} \\
\bottomrule
\end{tabular}
\caption{\textbf{Controls on the view-shift benchmark} (protocol of \cref{tab:jump}). The adapter control keeps \af's native VAE coding and 3D RoPE. Paired differences against \af in \cref{sec:supp:controls} use its run in our inference harness for the adapter control.}
\label{tab:supp:controls}
\end{table*}

\begin{table*}[!t]
\centering
\small
\setlength{\tabcolsep}{6pt}
\begin{tabular}{@{}lc ccc ccc@{}}
\toprule
 & & \multicolumn{3}{c}{All frames} & \multicolumn{3}{c}{Transition frames} \\
\cmidrule(lr){3-5}\cmidrule(l){6-8}
Method & Seed & PSNR\up & LPIPS\dn & FID\dn & PSNR\up & LPIPS\dn & FID\dn \\
\midrule
\af & 0 & 17.73 & 0.329 & 33.34 & 18.04 & 0.340 & 52.49 \\
\af & 1 & 17.72 & 0.328 & 33.10 & 18.04 & 0.340 & 52.49 \\
\af & 2 & 17.70 & 0.329 & 33.13 & 18.01 & 0.341 & 52.33 \\
\midrule
\vipfixer & 0 & 18.35 & 0.278 & 29.30 & 18.93 & 0.253 & 45.68 \\
\vipfixer & 1 & 18.36 & 0.278 & 29.21 & 18.95 & 0.253 & 45.82 \\
\vipfixer & 2 & 18.37 & 0.278 & 29.02 & 18.94 & 0.253 & 45.73 \\
\bottomrule
\end{tabular}
\caption{\textbf{Seed repeats on the view-shift benchmark.} \af is run in our inference harness, which matches its \cref{tab:jump} row in PSNR (all-frame LPIPS 0.329 vs.\ 0.337).}
\label{tab:supp:seeds}
\end{table*}

\paragraph{KV Cache.}
\label{sec:supp:sampler}
As described in \cref{sec:method:prelim}, the transformer predicts the flow-matching velocity used by \af's scheduler.
We use $N_{\mathrm{chunk}}=7$ latent frames per chunk and a 21-latent attention window comprising seven chunk-0 latents in training (seven \pmem latents in inference), seven latents from the previous chunk, and seven from the current chunk.
Within each chunk, retained past KV entries remain fixed while current-chunk entries are overwritten at every denoising call.

\paragraph{\taurope Implementation.}
\label{sec:supp:temporal}
We set the step bound in \cref{eq:tau} to $J=2$, the rotation--translation weight in \cref{eq:view_shift} to $\lambda=0.75$, and the view-shift threshold to $\delta_{\min}=10^\circ$; this threshold determines the camera groups of \vacodec and consequently the clamp in \cref{eq:view_change}.

\section{Additional Experimental Results}
\label{sec:supp:controls}

\paragraph{Fine-tuning \af.}
We train rank-64 LoRA adapters on \af while retaining its exact original architecture, including its native VAE coding and 3D RoPE, to isolate the effect of our training strategy and data. \cref{tab:supp:controls} shows that naively fine-tuning \af actually degrades the original model's performance. In particular, PSNR drops by $-$0.23\,dB over all frames and by $-$0.16\,dB at transitions, while FID worsens from $33.40$ to $39.28$ over all frames and from $52.76$ to $59.86$ at transitions; LPIPS stays close to \af ($0.338$ vs.\ $0.337$ over all frames). At transitions, \vipfixer outperforms this fine-tuned variant by +1.05\,dB. Together, these results highlight the importance of \vacodec, \taurope, and \pmem for high-performance, 3D-consistent novel view synthesis.

\begin{figure*}[t]
\centering
\includegraphics[width=\textwidth]{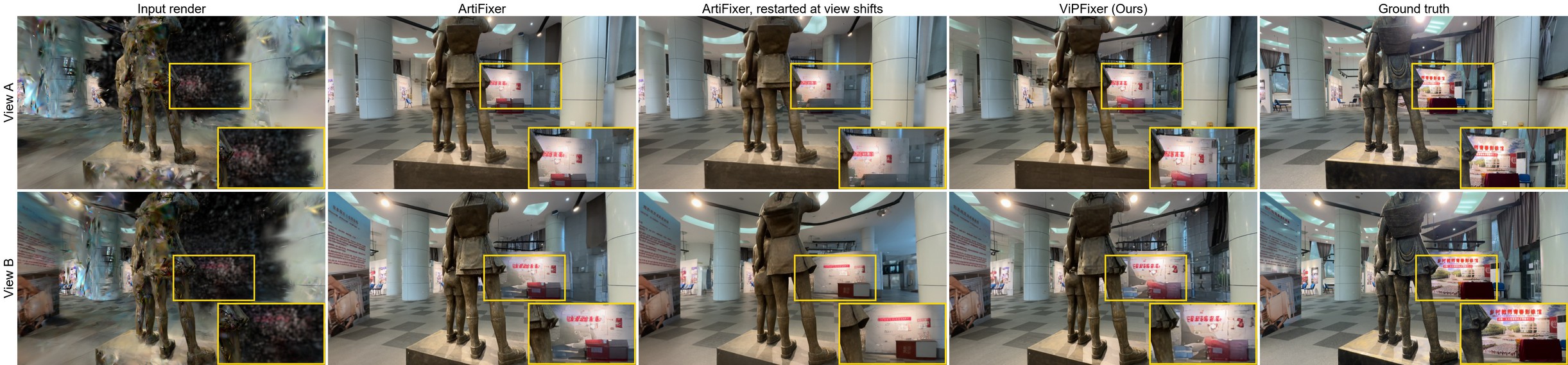}
\caption{\textbf{Cross-view inconsistency of restarting in empty regions.} Views A and B belong to different camera groups of a view-shift clip and look at the same region, which the 3DGS render leaves empty (input render). \af (restarted at every view shift) generates each group independently and fills this region differently in the two views (crops at the bottom right), whereas plain \af and \vipfixer generate it consistently, showcasing that naively splitting the target trajectory at view-shift into independent inputs hinders the 3D-consistency.}
\label{fig:supp:restart_void}
\end{figure*}

\begin{table}[t]
\centering
\small
\setlength{\tabcolsep}{5pt}
\begin{tabular}{@{}lc@{}}
\toprule
Method & Error\dn \\
\midrule
\af & 14.6 \\
\af + restarting at view shifts & 24.4 \\
\vipfixer & \textbf{14.0} \\
\bottomrule
\end{tabular}
\caption{\textbf{Cross-view consistency in empty regions} (314 view pairs, 25 clips). Mean absolute color difference (0--255) between two views from different camera groups at pixels matched by the ground-truth flow and empty in the render.}
\label{tab:supp:xview}
\end{table}

\paragraph{Restarting \af at every view shift.}
Variant (e) of \cref{tab:ablation} shows that \vacodec alone, without \taurope, degrades \af.
A straightforward training-free alternative is to split the trajectory at every view shift and generate each continuous camera group as an independent clip with a fresh KV cache.
However, restarting cannot leverage the consistency of the video-based generation. \cref{fig:supp:restart_void} shows the cross-view inconsistency that the independent generation of each camera group causes in empty regions of the render. As shown in the crops, the text on the wall and the object on the floor change significantly between two views of the same region, which per-frame metrics cannot capture. To quantify this inconsistency, we take pairs of frames from different camera groups (5--40$^\circ$ apart), match their pixels with the optical flow between the ground-truth frames, and average the absolute color difference of the outputs (0--255) over matched pixels that are empty in the render. Over 314 view pairs from 25 clips (\cref{tab:supp:xview}), \af with restarting reaches 24.4, compared with 14.6 for \af and 14.0 for \vipfixer. This emphasizes the importance of autoregressive generation for consistent content in empty regions. Moreover, the released \af generates in blocks of 7 latent frames and pads every clip to whole blocks by repeating its last frame. Hence, with restarting at view shifts, the 205 camera groups of the 52 view-shift clips need 231 blocks instead of 104, and 43\% of the generated latent frames are padding, resulting in about $2\times$ slower inference than \af.
From the per-block generation times of \af, we estimate 0.66\,s per frame for restarting, compared with 0.32\,s for \af and 0.46\,s for \vipfixer (see \cref{tab:jump}).
\vipfixer is thus more consistent, more accurate, and $1.4\times$ faster than \af with restarting. Its PSNR is 0.50\,dB higher over all frames and 0.39\,dB higher at transitions (see \cref{tab:supp:controls}).


\begin{table*}[!t]
\centering
\small
\setlength{\tabcolsep}{5pt}
\begin{tabular}{@{}l ccc cc cc@{}}
\toprule
 & \multicolumn{3}{c}{Full image, no masks} & \multicolumn{2}{c}{Covered pixels} & \multicolumn{2}{c}{Empty pixels} \\
\cmidrule(lr){2-4}\cmidrule(lr){5-6}\cmidrule(l){7-8}
Method & PSNR\up & LPIPS\dn & FID\dn & \psnrc\up & \lpipsc\dn & PSNR$_\text{emp}$\up & LPIPS$_\text{emp}$\dn \\
\midrule
3DGUT render & 15.18 & 0.459 & 155.62 & 15.49 & 0.505 & 8.72 & 0.723 \\
\af & 18.16 & 0.367 & 47.03 & 18.36 & 0.377 & 16.10 & 0.489 \\
\vipfixer & \textbf{18.53} & \textbf{0.349} & \textbf{41.17} & \textbf{18.73} & \textbf{0.334} & \textbf{16.67} & \textbf{0.458} \\
\bottomrule
\end{tabular}
\caption{\textbf{Nerfbusters without visibility masks.} Full-image metrics are frame-weighted (\af's script); covered and
empty pixels (render opacity $\geq 0.5$ or below) are averaged per frame, then per scene, then over scenes.}
\label{tab:supp:nb}
\end{table*}

\begin{table*}[!t]
\centering
\small
\setlength{\tabcolsep}{4.5pt}
\begin{tabular}{@{}l c c c c c c c c c c c c@{}}
\toprule
Scene & aloe & art & car & century & flowers & garbage & picnic & pikachu & pipe & plant & roses & table \\
\midrule
Frames & 186 & 179 & 178 & 181 & 163 & 179 & 152 & 179 & 163 & 199 & 191 & 96 \\
\af & 19.02 & 16.89 & 17.97 & 17.16 & 19.23 & 20.37 & 19.06 & 30.47 & 19.90 & 22.11 & 23.36 & 21.83 \\
\vipfixer & 19.54 & 16.95 & 18.39 & 17.44 & 19.23 & 21.04 & 18.99 & 30.45 & 20.00 & 23.78 & 23.43 & 22.70 \\
\bottomrule
\end{tabular}
\caption{\textbf{Nerfbusters per scene}, PSNR with the visibility masks (paper metric).}
\label{tab:supp:nbscene}
\end{table*}

\begin{table*}[!t]
\centering
\small
\setlength{\tabcolsep}{5pt}
\begin{tabular}{@{}l ccc ccc ccc@{}}
\toprule
 & \multicolumn{3}{c}{Nerfbusters} & \multicolumn{3}{c}{DL3DV, artifact removal} & \multicolumn{3}{c}{DL3DV, sparse-view completion} \\
\cmidrule(lr){2-4}\cmidrule(lr){5-7}\cmidrule(l){8-10}
Method & \psnrc\up & \lpipsc\dn & FID\dn & \psnrc\up & \lpipsc\dn & FID\dn & PSNR\up & LPIPS\dn & FID\dn \\
\midrule
\af & 19.83 & 0.254 & 37.78 & 19.73 & 0.231 & 20.85 & 19.75 & 0.303 & 12.22 \\
\af{}3D & 20.24 & 0.267 & 39.67 & 20.14 & 0.256 & 24.27 & 19.92 & 0.306 & 16.28 \\
\midrule
\vipfixer & 21.15 & \textbf{0.214} & \textbf{28.22} & 20.03 & \textbf{0.215} & \textbf{18.36} & 20.43 & 0.287 & \textbf{10.67} \\
\vipfixer{}3D & \textbf{21.56} & 0.222 & 31.86 & \textbf{20.42} & 0.220 & 21.13 & \textbf{20.91} & \textbf{0.277} & 14.22 \\
\bottomrule
\end{tabular}
\caption{\textbf{3D-distilled variants} following the protocols of \cref{tab:main}. The \af rows are the published results~\cite{delutio2026artifixer}; \vipfixer{}3D follows its released distillation recipe with the two changes described in \cref{sec:supp:3d}.}
\label{tab:supp:3d}
\end{table*}

\paragraph{Seeds.}
 \cref{tab:supp:seeds} repeats the view-shift benchmark with more seeds.
Neither method changes by more than 0.03\,dB or 0.001 in LPIPS.
The lead of \vipfixer over \af is +0.62, +0.64, and +0.67\,dB over all frames, and +0.89, +0.91, and +0.93\,dB at transitions, for seeds 0, 1, and 2.

\section{Nerfbusters}
\label{sec:supp:nb}

\cref{tab:supp:nb} scores Nerfbusters without masks, and separately on the pixels the render covers and those it leaves empty.
The lead is the same without masks. \vipfixer outperforms the baseline in PSNR +0.37\,dB, LPIPS $-$0.018, and FID 47.0 to 41.2.
On covered pixels, \vipfixer is +0.37\,dB with \lpipsc $-$0.042; on empty pixels +0.56\,dB.
\cref{tab:supp:nbscene} further provides the per-scene quantitative results.

\section{3D Distillation}
\label{sec:supp:3d}

\af also reports a variant that distills its outputs into the reconstruction (\af{}3D).
We apply the released recipe to \vipfixer as conducting a new 3DGUT reconstruction is fitted for 30,000 steps on the training views and our outputs.
\cref{tab:supp:3d} compares it with the published \af variant following the protocols of \cref{tab:main}.
\vipfixer{}3D has higher PSNR and lower LPIPS and FID than \af{}3D on all three benchmarks.
Relative to direct \vipfixer, the 3D step raises PSNR by +0.41, +0.39, and +0.48\,dB on Nerfbusters, DL3DV artifact removal, and sparse-view DL3DV, respectively. However, they incur a higher FID.

\section{Limitations}

Like prior 3DGS fixers~\cite{delutio2026artifixer}, \vipfixer targets static scenes and therefore cannot handle dynamic motion. Extending our framework to dynamic environments by incorporating time-aware embeddings and motion-tracking conditioning for 4D novel view synthesis is a promising direction for future work. Furthermore, the current output resolution is bounded by the base video diffusion backbone; adopting a Pixel Diffusion Decoder~\cite{lu2026pid} with additional multi-scale 3D consistency constraints could enable consistent, alias-free, multi-resolution generation.

\end{document}